\documentclass[sigconf,screen,nonacm]{p2gacmart}
\usepackage{booktabs,tabularx,xspace,tikz,enumitem,float}
\usepackage{subcaption,needspace}
\usepackage[capitalise]{cleveref}
\makeatletter
\newcommand{\paragraphcompact}{\def\@toclevel{4}%
  \@startsection{paragraph}{4}{\z@}%
  {-.25\baselineskip \@plus -1\p@ \@minus -.1\p@}%
  {-3.5\p@}%
  {\ACM@NRadjust{\@parfont\@adddotafter}}}
\makeatother
\crefname{figure}{Fig.}{Figs.}
\Crefname{figure}{Fig.}{Figs.}
\crefname{table}{Tab.}{Tabs.}
\Crefname{table}{Tab.}{Tabs.}
\crefname{section}{Sec.}{Secs.}
\Crefname{section}{Sec.}{Secs.}
\newcolumntype{Y}{>{\raggedright\arraybackslash}X}
\newcommand{\resource}{Problem2Graph\xspace}
\setcopyright{none}
\renewcommand{\footnotetextcopyrightpermission}[1]{}

\title[Problem2Graph: A Dataset Pairing Problem Descriptions Grounded in Real-World Scenarios with Graph Formulations]{Problem2Graph: A Dataset Pairing Problem Descriptions Grounded in Real-World Scenarios with Graph Formulations}
\author{Fanchen Bu}
\email{boqvezen97@kaist.ac.kr}
\affiliation{\institution{KAIST EE}\city{Daejeon}\country{Korea}}
\author{Soo Yong Lee}
\email{syleetolow@kaist.ac.kr}
\affiliation{\institution{KAIST AI}\city{Seoul}\country{Korea}}
\author{Kijung Shin}
\email{kijungs@kaist.ac.kr}
\affiliation{\institution{KAIST AI \& EE}\city{Seoul}\country{Korea}}

\begin{document}
\begin{abstract}
Many real-world problems can be formulated on graphs by identifying the relevant entities, their relationships, and the desired outcomes.
Such a formulation helps decision makers understand how the connections among entities affect their desired outcomes.
Pairs of problem descriptions and reference graph formulations are useful in several settings.
For example, instructors can use these pairs to create graph-modeling exercises with reference answers, and researchers can use them as training data for models that extract graph objectives from text.
Yet few collections offer such description--formulation pairs.

To this end, we present \resource, a dataset of 324 synthetic problem descriptions grounded in 54 real-world application scenarios.
The descriptions are written in three genres (operational emails, team conversations, and meeting notes).
Each description comes with a reference graph formulation that specifies what the nodes and edges represent and which graph objectives the decision calls for.
We also provide the generation pipeline so users can extend the dataset with new scenarios and new problems.

To make the descriptions realistic and faithful to their formulations, we ground each scenario in published references and specify the reference graph formulation before drafting each description.
Our generation pipeline assigns writing, rephrasing, and refinement to different models, two of which also independently review each problem description.
As a final quality-control criterion, we require two models not involved in generation to independently recover the intended objectives from every problem description.
\end{abstract}
\maketitle

\section{Introduction}
Many real-world problems can be formulated on graphs by identifying the relevant entities, their relationships, and the desired outcomes~\citep{newman2003complex}.
Such a formulation helps decision makers understand how the connections among entities affect their desired outcomes.
In \cref{tab:example}, a Web team wants to choose a deliberately fragile case for a site navigation exercise. The conversation reveals what the team is looking for, and the paired reference graph formulation shows how the request translates into nodes, edges, and objectives.

\begin{table}[t]
\small
\caption{An example from \resource pairing a problem description with its reference graph formulation. The formulation specifies what nodes and edges represent and which objectives guide the choice.
Each objective is represented as a triple of objective family, direction, and decision type.}
\label{tab:example}
\vspace{-2mm}
\begin{tabularx}{\linewidth}{@{}l@{\hspace{0.8em}}Y@{}}
\toprule
\multicolumn{2}{@{}l@{}}{\textbf{Problem description (team conversation)}}\\
\multicolumn{2}{@{}p{\linewidth}@{}}{\textbf{Maya}, \emph{content lead}: For the site navigation review, can we pick a reference case for the diagnostic exercise from the existing audit shortlist? The cases have matched page rosters, so we can use the comparisons as they are.}\\
\multicolumn{2}{@{}p{\linewidth}@{}}{\textbf{Jon}, \emph{navigation editor}: What sort of reference are we looking for?}\\
\multicolumn{2}{@{}p{\linewidth}@{}}{\textbf{Maya}: Deliberately fragile. I'd like a case where direct hyperlinks from one page to another show a weaker tendency to stay within the same site section than in the other shortlisted cases. Use the sections recorded in the audit material.}\\
\multicolumn{2}{@{}p{\linewidth}@{}}{\textbf{Priya}, \emph{web analyst}: Should we also check whether visitors can still get from the designated starting page to the target page if one hyperlink breaks?}\\
\multicolumn{2}{@{}p{\linewidth}@{}}{\textbf{Maya}: Yes. I'd prefer a case where losing a single hyperlink is more likely to leave visitors with no route from that starting page to the target. Both points should count.}\\
\multicolumn{2}{@{}p{\linewidth}@{}}{\textbf{Priya}: Got it. I'll review the shortlist against both and recommend one existing case for the exercise.}\\
\multicolumn{2}{@{}p{\linewidth}@{}}{\textbf{Jon}: Please include the case name and a brief note on how it compares on each point, so we can confirm it at the navigation review.}\\
\midrule
\multicolumn{2}{@{}l@{}}{\textbf{Reference graph formulation}}\\
\textit{Node meaning} & Web page.\\
\textit{Edge meaning} & A direct hyperlink from one page to another.\\
\textit{Objective 1} & Community separation $\cdot$ Reduce $\cdot$ Selection\\
\textit{Objective 2} & Robustness $\cdot$ Reduce $\cdot$ Selection\\
\bottomrule
\end{tabularx}
\par\vspace{-2mm}
\end{table}

\begin{figure*}[t]
\centering
\begin{tikzpicture}[
  x=1pt, y=1pt,
  box/.style={draw=black!40, fill=black!3, rounded corners=2pt,
    align=center, font=\small, inner sep=1.5pt, outer sep=0pt},
  field/.style={box, text width=60pt, minimum height=26pt},
  domain box/.style={box, text width=70pt, minimum height=26pt, inner sep=1.5pt},
  scenario box/.style={box, text width=41pt, minimum height=26pt,
    font=\footnotesize, inner sep=1.5pt},
  example/.style={draw=blue!60!black, fill=blue!7, font=\small\bfseries},
  level label/.style={anchor=east, align=right, font=\small, inner sep=0pt},
  connector/.style={draw=black!50},
  selected edge/.style={draw=blue!60!black, semithick}
]
\node[level label] at (-221,0) {\textbf{Field}\\6 total};
\node[level label] at (-221,-39) {\textbf{Domain}\\3 per field\\18 total};
\node[level label] at (-221,-74) {\textbf{Scenario}\\3 per domain\\54 total};

\node[field] (infrastructure) at (-172.5,0) {Infrastructure\\\& Mobility};
\node[field] (biology) at (-103.5,0) {Biological \&\\Ecological};
\node[field] (social) at (-34.5,0) {Social \&\\Institutional};
\node[field, example] (information) at (34.5,0) {Information \&\\Knowledge};
\node[field] (computing) at (103.5,0) {Computing \&\\Cyber};
\node[field] (economics) at (172.5,0) {Economic \&\\Financial};

\node[domain box] (scholarly) at (-145,-39) {Scholarly \&\\Citation Networks};
\node[domain box, example] (web) at (0,-39) {Web \& Media\\Networks};
\node[domain box] (semantic) at (145,-39) {Semantic \&\\Linguistic Networks};

\node[scenario box] (paper-citation) at (-192,-74) {Paper\\citation};
\node[scenario box] (paper-similarity) at (-145,-74) {Scholarly-\\paper content\\similarity};
\node[scenario box] (bibliographic-coupling) at (-98,-74) {Bibliographic\\coupling};
\node[scenario box, example, font=\footnotesize\bfseries] (hyperlink) at (-47,-74) {Hyperlink\\topology};
\node[scenario box] (clickstream) at (0,-74) {Clickstream\\navigation};
\node[scenario box] (news) at (47,-74) {News\\republication};
\node[scenario box] (syntactic-dependency) at (98,-74) {Word-type\\syntactic\\dependency};
\node[scenario box] (lexical-hypernymy) at (145,-74) {Immediate\\lexical\\hypernymy};
\node[scenario box] (word-cooccurrence) at (192,-74) {Word\\co-occurrence};

\draw[connector] (scholarly.north) -- (-145,-21.5) -- (145,-21.5) -- (semantic.north);
\draw[selected edge] (information.south) |- (0,-21.5) -- (web.north);

\draw[connector] (paper-citation.north) -- (-192,-56.5) -- (-98,-56.5) -- (bibliographic-coupling.north);
\draw[connector] (scholarly.south) -- (paper-similarity.north);
\draw[connector] (clickstream.north) -- (0,-56.5) -| (news.north);
\draw[selected edge] (web.south) -- (0,-56.5) -| (hyperlink.north);
\draw[connector] (syntactic-dependency.north) -- (98,-56.5) -- (192,-56.5) -- (word-cooccurrence.north);
\draw[connector] (semantic.south) -- (lexical-hypernymy.north);
\end{tikzpicture}
\vspace{-3mm}
\caption{Application scenario taxonomy for \resource. Each of the six fields contains three domains, and each domain contains three scenarios. The figure shows all nine scenarios in Information \& Knowledge Systems. Each field, domain, and scenario is grounded in published references. At the scenario level, these references inform the node and edge meanings. The highlighted path illustrates the scenario underlying \cref{tab:example}.}
\vspace{-2mm}
\label{fig:collection-structure}
\Description{The taxonomy has six fields, three domains per field, and three scenarios per domain. Information and Knowledge Systems is expanded. Scholarly and Citation Networks branches to Paper citation, Scholarly-paper content similarity, and Bibliographic coupling. Web and Media Networks branches to Hyperlink topology, Clickstream navigation, and News republication. Semantic and Linguistic Networks branches to Word-type syntactic dependency, Immediate lexical hypernymy, and Word co-occurrence. The highlighted path runs from Information and Knowledge Systems through Web and Media Networks to Hyperlink topology.}
\end{figure*}
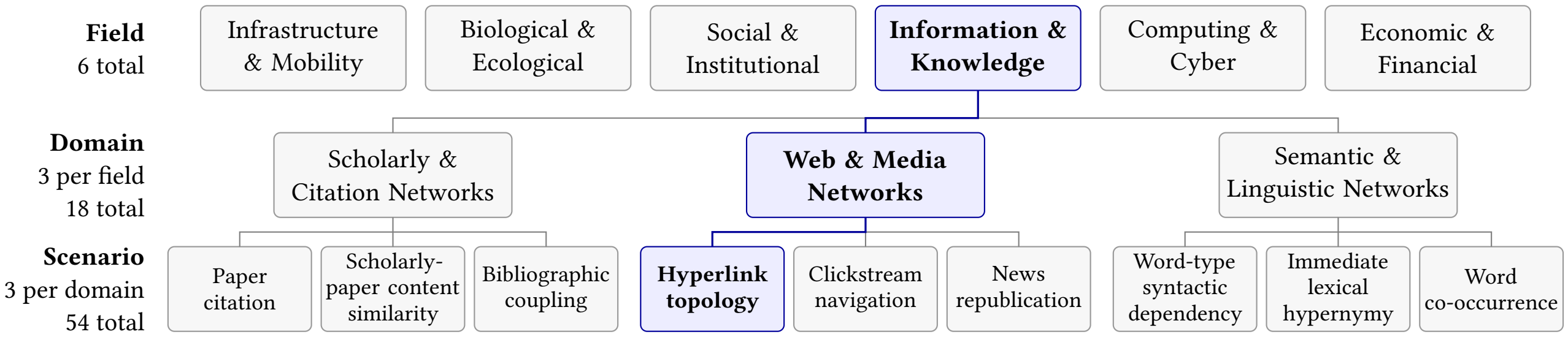

\begin{figure*}[!t]
\centering
\vspace{4pt}
\captionsetup[subfigure]{justification=raggedright,singlelinecheck=false,position=top,skip=3pt}
\begin{subfigure}[t]{.30\textwidth}
  \caption{Operational email}
  \small\raggedright
  Subject: Restricted-coverage case for navigation review\par
  Hi Maya,\par
  For the site navigation review, could you prepare a restricted-coverage reference case in the comparison view?\par
  [\ldots]\par
  Please send the team your recommendation along with the options you applied, so we can compare the case with the baseline.\par
  Thanks,\par
  Leah
\end{subfigure}\hfill
\begin{subfigure}[t]{.32\textwidth}
  \caption{Team conversation}
  \small\raggedright
  Maya: For the navigation review, can you run a planning replay in the comparison view using the documented link-availability options?\par
  Jon: Sure. Should I pick a combination before I change anything?\par
  Maya: Yes. Pick an eligible combination that gives us a higher share of eligible page pairs joined by a direct hyperlink from the source page to the destination page. [\ldots]\par
  Jon: Got it. I'll check the options against the page and hyperlink records, apply the combination I choose in the comparison view, [\ldots]
\end{subfigure}\hfill
\begin{subfigure}[t]{.30\textwidth}
  \caption{Meeting notes}
  \small\raggedright
  \textbf{Discussion}\par
  [\ldots]\par
  \textbullet\ They also want the shortest available route from the agreed starting page to the target page to be short. [\ldots]\par
  \textbf{Request}\par
  \textbullet\ Recommend one existing case from the shortlist that best meets both preferences.\par
  \textbf{Follow-up}\par
  \textbullet\ Navigation analyst to check the shortlisted cases against the hyperlink records and bring a single recommendation to the editors.
\end{subfigure}
\vspace{-3mm}
\caption{Excerpts from three problem descriptions in the Hyperlink topology scenario. The operational email frames its request with a greeting and sign-off, the team conversation clarifies a request through speaker turns, and the meeting notes use headings to distinguish discussion, the request, and follow-up.}
\vspace{-2mm}
\label{fig:genre-examples}
\Description{Three excerpts show an email opening and sign-off separated by an ellipsis, four turns in a team conversation, and meeting notes with separate discussion, request, and follow-up headings.}
\end{figure*}

\begin{table*}[t]
\small
\caption{Example references for the field, domain, and scenario behind the problem description in \cref{tab:example}. In \resource, each field, domain, and scenario includes published references. These establish the application context at the field and domain levels and inform the scope, node meaning, and edge meaning of each scenario.}
\vspace{-3mm}
\label{tab:grounding-example}
\begin{tabularx}{\linewidth}{@{}l@{\hspace{1em}}l@{\hspace{1em}}Y@{}}
\toprule
\textbf{Taxonomy entry} & \textbf{References} & \textbf{What they inform}\\
\midrule
\emph{Field}\enspace Information \& Knowledge Systems & \citet{newman2003complex} & Information networks within the study of complex networks.\\
\emph{Domain}\enspace Web \& Media Networks & \citet{park2003hyperlink}, \citet{montgomery2004clickstream} & Hyperlinks and clickstreams as ways to study web navigation.\\
\emph{Scenario}\enspace Hyperlink topology & \citet{park2003hyperlink} & Web pages as nodes and hyperlinks as edges.\\
\bottomrule
\end{tabularx}
\vspace{-2mm}
\end{table*}

Pairing a problem description with its reference graph formulation is useful in several settings.
Graph-modeling exercises have been used to teach concepts such as reachability and shortest paths~\citep{cordero2022graphmodeling}.
For example, an instructor could give students the conversation from \cref{tab:example} with the formulation withheld. Students could identify the nodes, edges, and objectives and explain why the team prefers lower robustness.
The instructor could then use the formulation as a reference answer and ask how it would change if the team instead wanted to redesign the site to make its navigation more resilient to hyperlink failures.
A researcher could use the same pair to train a model to extract graph objectives from text, following prior work that uses synthetic examples to train models to formulate optimization problems~\citep{huang2025orlm}.

Several benchmarks already connect natural-language descriptions to problem formulations.
For example, G-REAL asks models to infer the graph structure and problem type from an application description and evaluates the resulting solution~\citep{yuan2025magts}.
NL4Opt pairs natural-language descriptions with annotations for formulating linear programs~\citep{ramamonjison2022nl4opt}.
However, few resources explicitly provide graph formulations as reference answers, specifying both what the nodes and edges represent and which graph objectives the problem calls for.
Such references allow researchers and instructors to examine graph formulation independently of problem solving.

To this end, we present \resource, a dataset of 324 synthetic problem descriptions grounded in 54 real-world application scenarios.
The descriptions are written in three genres (operational emails, team conversations, and meeting notes).
These formats vary how a problem is communicated, and the shared formulation schema gives readers a consistent way to describe the graph and objectives across these formats.
Each description is paired with a reference graph formulation that specifies what the nodes and edges represent and which graph objectives the decision calls for.
We also provide the generation pipeline so users can extend the dataset to new scenarios or explore new problems.

To make the descriptions realistic and faithful to their formulations, we ground each scenario in published references and specify the reference graph formulation before drafting each description.
The references inform what the nodes and edges represent in each scenario.
To reduce reliance on any single model's writing style and interpretations, we assign writing, rephrasing, and refinement to different models, allowing each subsequent model to review and improve the preceding model's output.
Two model reviewers check whether the decision is plausible, whether the text supports the reference formulation, and whether the description reads naturally in its genre and uses language appropriate for its intended audience.

To ensure that the intended objectives can be inferred from the problem descriptions, we impose an additional quality-control criterion.
Two models not involved in generation independently infer the objectives from each description and shared objective definitions.
When recovery failures reveal unclear or confusing wording, we revise the description and repeat verification.
We include a description in the dataset only when both models recover the exact intended objective set.

The project page provides a browser for the dataset and documentation for reuse and extension.\footnote{See \url{https://problem2graph.github.io/}.} 
The release package includes the data and code for generation and verification.\footnote{See \url{https://github.com/Problem2Graph/problem2graph/releases/tag/v1.0.2}.}

\section{The Problem2Graph Dataset}
\label{sec:resource}

Each pair in \resource draws on an \emph{application scenario} that defines the setting and what the nodes and edges represent. The reference formulation uses a shared \emph{objective schema} to record what the decision aims to achieve and what kind of decision it involves.

\paragraphcompact{Real-world application scenarios.}
Each problem description in \resource draws on an application scenario grounded in published references.\footnote{Appendix~\ref{app:scenarios} gives the full hierarchy, assumptions and sources. Browse it at \url{https://problem2graph.github.io/taxonomy/}.} The scenario describes the real-world setting and specifies which entities become nodes and which relationships become edges. We group related scenarios into domains and related domains into fields. As shown in \cref{fig:collection-structure}, the taxonomy contains 6 fields, 18 domains, and 54 scenarios.
The fields cover infrastructure and mobility~\citep{barthelemy2011spatial}, biology and ecology~\citep{proulx2005network}, social and institutional systems~\citep{borgatti2009network}, information and knowledge~\citep{newman2003complex,perianes2016bibliometric}, computing and cyber systems~\citep{myers2003software}, and economics and finance~\citep{carvalho2019production}.
\Cref{fig:collection-structure} traces the scenario in \cref{tab:example}, which draws on published methods for collecting and analyzing web hyperlinks~\citep{park2003hyperlink}, where we represent each page in a crawl snapshot as a node and each hyperlink as an edge.

\paragraphcompact{Objective schema.}
The same application scenario can give rise to decisions with different goals. To describe these goals consistently, we record each objective as a triple (\emph{family}, \emph{direction}, \emph{decision type}) that captures the desired outcome and the kind of decision involved.\footnote{Appendix~\ref{app:objectives} defines each objective family and gives examples. Browse them at \url{https://problem2graph.github.io/objectives/}.}
\begin{itemize}[labelindent=0pt,leftmargin=*,nosep]
  \item \textbf{Objective family} identifies the graph property the decision targets. The six families are reachability, robustness, centrality, path distance, density, and community separation.
  \item \textbf{Direction} specifies whether to promote or reduce that property.
  \item \textbf{Decision type} specifies whether to select an existing option or intervene to change the graph.
\end{itemize}
For example, the first objective in \cref{tab:example} is \emph{Community separation} $\cdot$ \emph{Reduce} $\cdot$ \emph{Selection}. The site's sections define communities of pages. The team prefers a case where hyperlinks show a weaker tendency to stay within the same section than in other cases (\emph{reduce}). The team asks Priya to choose an existing case from a shortlist (\emph{selection}), considering both community separation and robustness.

\paragraphcompact{Problem descriptions and formulations.}
Each synthetic problem description is paired with a reference graph formulation. The formulation combines the scenario's node and edge meanings with the decision's objectives in the shared schema.
Each description is written in one of three \emph{genres} (operational email, team conversation, or meeting notes), reflecting different ways teams communicate decisions.
\Cref{fig:genre-examples} shows examples of the three genres.
The team conversation in \cref{tab:example} draws on the Hyperlink topology scenario shown in \cref{fig:collection-structure}.
Its formulation records the team's preferences for weaker separation between site sections and lower robustness to the loss of a hyperlink.
In total, \resource contains 324 items across 54 scenarios.
Each scenario contributes 6 items, with two per genre and two at each objective count (one, two, or three).
Across the collection, the 648 objectives cover all 24 combinations of family, direction, and decision type. 
Each family appears 108 times, and each combination appears between 19 and 35 times.

\setlength{\intextsep}{4pt}
\Needspace{13\baselineskip}
\begin{figure}[t!]
\centering
\resizebox{\linewidth}{!}{%
\begin{tikzpicture}[x=1pt, y=1pt, >=stealth,
  box/.style={draw=black!45, fill=black!3, text=black, rounded corners=2pt,
    align=center, font=\small, inner sep=3pt, outer sep=0pt},
  stage/.style={draw=black!55, dashed, rounded corners=2pt},
  stage title/.style={fill=white, font=\small\bfseries, inner xsep=3pt, inner ysep=0pt},
  flow/.style={->, draw=black!70},
  label text/.style={text=black, align=center, font=\footnotesize, inner sep=1pt}
]
\draw[stage] (-133,-17) rectangle (96,-41);
\node[stage title] at (-18,-17) {Generation};
\draw[stage] (-133,-47) rectangle (96,-73);
\node[stage title] at (-18,-47) {Verification};

\node[box] (preparation) at (-18,0) {\textbf{Preparation}\\Choose a scenario and genre, and set the formulation.};
\node[box] (write) at (-96,-30) {\raisebox{-.25\height}{\includegraphics[height=13pt]{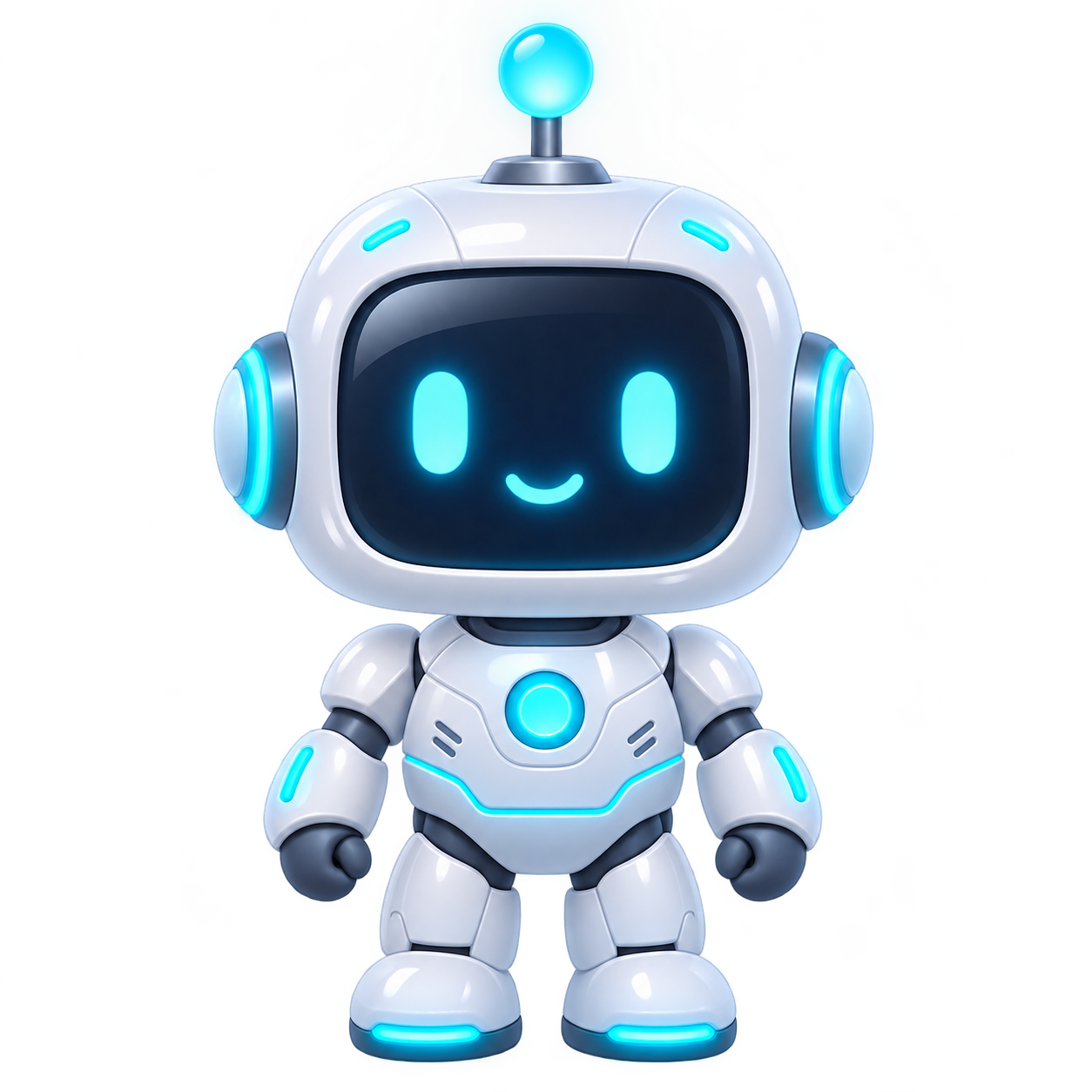}}{\scriptsize\bfseries A}\enspace Writer};
\node[box] (rephrase) at (-18,-30) {\raisebox{-.25\height}{\includegraphics[height=13pt]{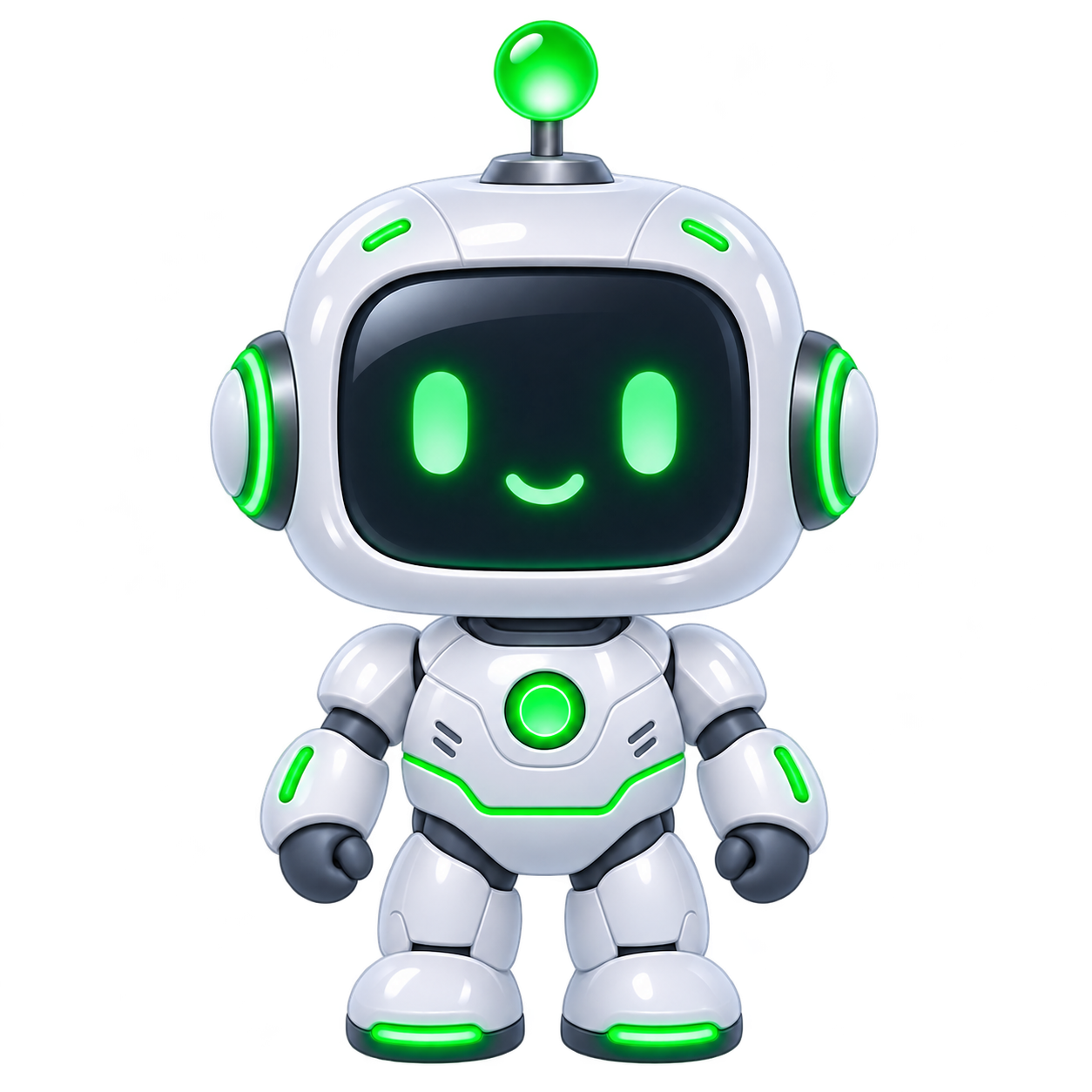}}{\scriptsize\bfseries B}\enspace Rephraser};
\node[box] (refine) at (60,-30) {\raisebox{-.25\height}{\includegraphics[height=13pt]{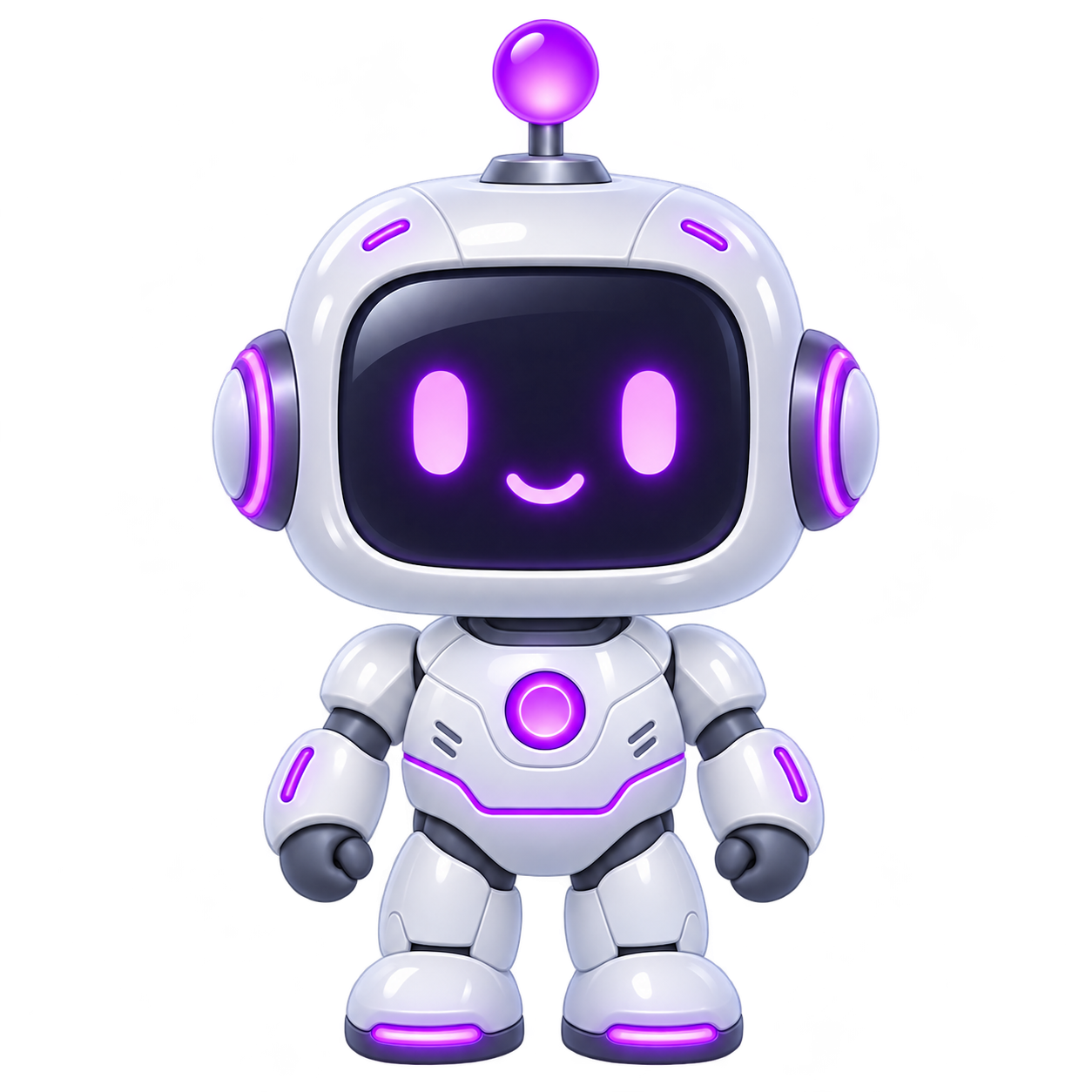}}{\scriptsize\bfseries C}\enspace Refiner};
\node[box] (review) at (53,-60) {Reviewers\enspace
  \raisebox{-.25\height}{\includegraphics[height=13pt]{writer-gpt-6-1-terra.png}}{\scriptsize\bfseries A}\,
  \raisebox{-.25\height}{\includegraphics[height=13pt]{rephraser-claude-haiku-5-5.png}}{\scriptsize\bfseries B}};
\node[box] (recover) at (-84,-60) {Recoverers\enspace
  \raisebox{-.25\height}{\includegraphics[height=13pt]{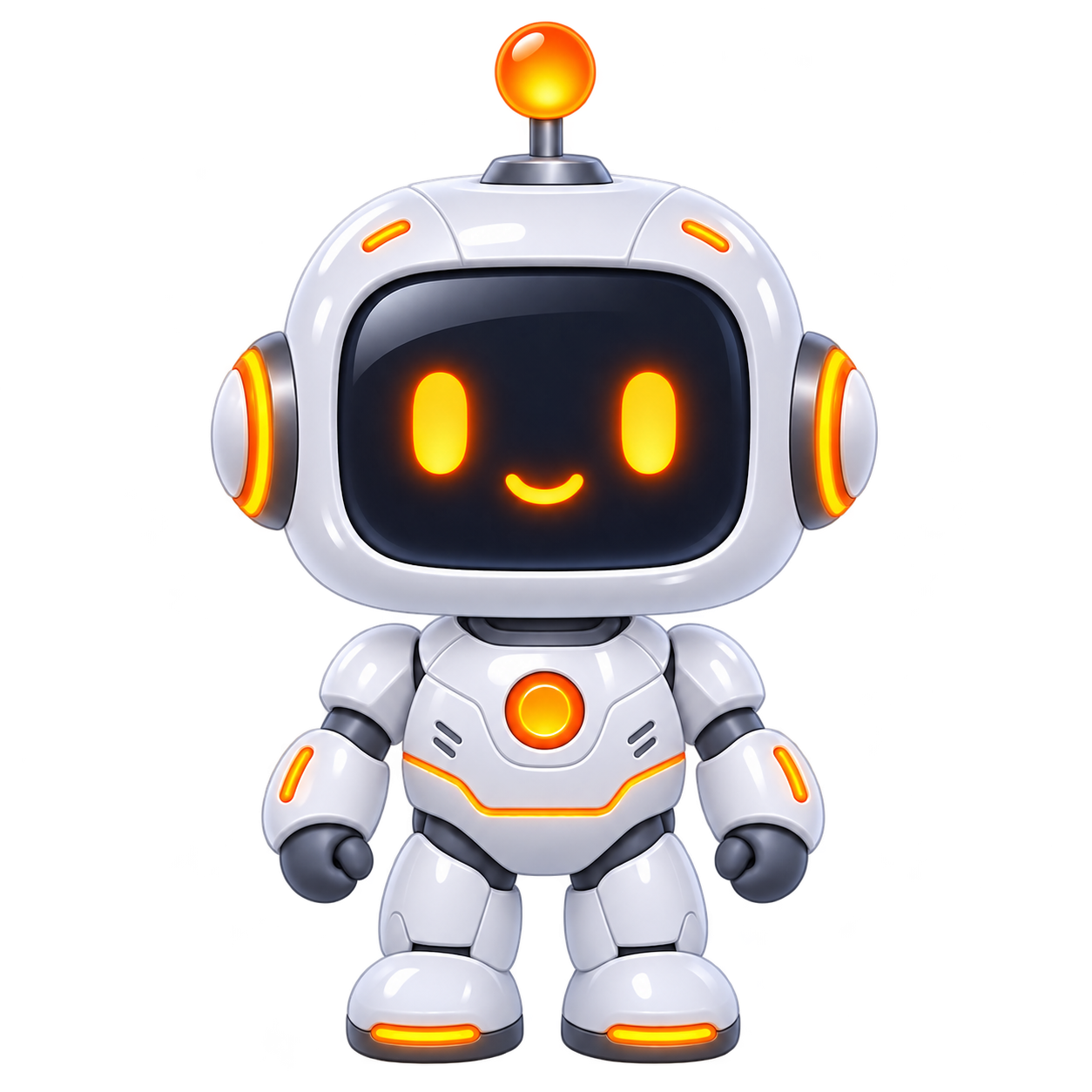}}{\scriptsize\bfseries D}\,
  \raisebox{-.25\height}{\includegraphics[height=13pt]{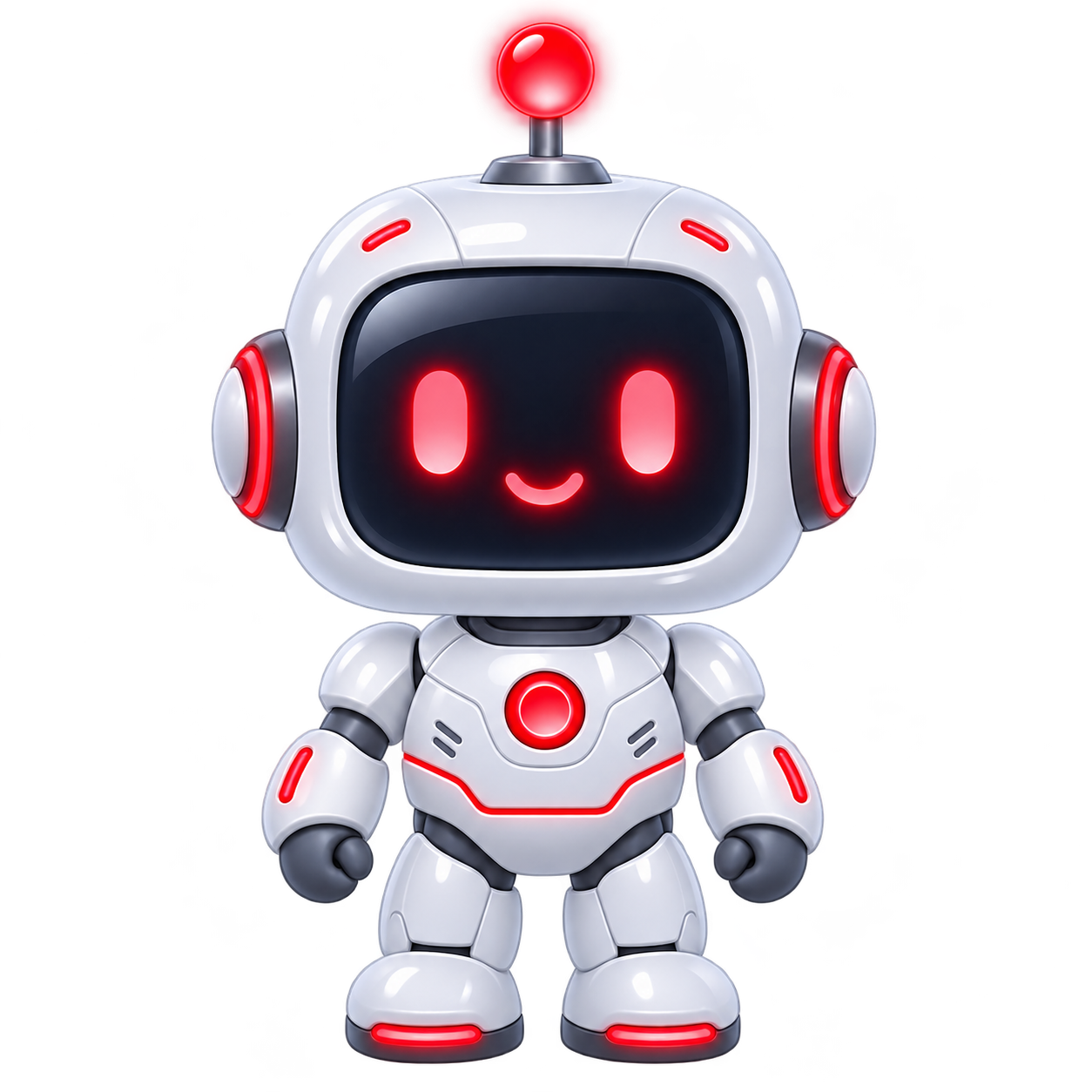}}{\scriptsize\bfseries E}};

\draw[flow] (preparation.south -| write.north) -- (write.north);
\draw[flow] (write.east) -- (rephrase.west);
\draw[flow] (rephrase.east) -- (refine.west);
\draw[flow] (refine.south) -- (refine.south |- review.north);
\draw[flow] (review.west) -- node[label text, below=1pt] {Both pass} (recover.east);
\draw[flow] (review.east) -- (116,-60)
  |- node[label text, pos=.34, left=1pt, fill=white] {If review\\fails} (refine.east);
\end{tikzpicture}%
}
\vspace{-3mm}
\caption{Construction and quality control in \resource.
During \emph{preparation}, we select a scenario and genre and set the reference formulation.
During \emph{generation}, three distinct models write, rephrase, and refine the problem description.
During \emph{verification}, two editorial reviewers assess the description. After they approve it, two separate models infer the objectives from the description. Both must recover the exact objective set for the pair to enter the collection.}
\label{fig:construction-workflow}
\Description{Preparation uses a reference-grounded scenario, selected objectives, and a genre to set the reference graph formulation. Three distinct models write, rephrase, and refine the problem description. The writer and rephraser icons illustrate the reviewer pair when the refiner was the last editor. Repairable findings can return to the refiner. After two reviewer passes, two separate models try to recover the intended objectives.}
\vspace{-3mm}
\end{figure}

\section{Construction and Quality Control}
\label{sec:construction}

We construct each pair by specifying the reference formulation, generating a problem description, and checking that the description conveys the intended graph and objectives. \Cref{fig:construction-workflow} outlines the workflow, and \cref{tab:quality-controls} shows how it supports and checks realism, semantic fidelity, and naturalness.

\begin{table}[!htbp]
\small
\caption{Quality targets and checks for \resource. Each row points to the steps that support or assess a property of the problem descriptions.}
\vspace{-3mm}
\label{tab:quality-controls}
\begin{tabularx}{\linewidth}{@{}l@{\hspace{.65em}}Y@{}}
\toprule
\textbf{Property} & \textbf{How we support and check it}\\
\midrule
Realism & We ground scenarios in published references and ensure that the objectives fit the scenario and make sense together (see the ``preparation'' paragraph and \cref{sec:resource}).\\
\addlinespace[2pt]
Semantic fidelity & We set the reference formulation before drafting (see ``preparation'') and test whether separate models can infer the exact objective set from the description (see ``verification through objective recovery'').\\
\addlinespace[2pt]
Naturalness & The Writer and Rephraser tailor the text to its intended audience and genre (see the ``generation'' paragraph).\\
\midrule
All three & Two reviewer models assess each problem description for realism, semantic fidelity, and naturalness (see the ``verification through editorial review'' paragraph).\\
\bottomrule
\end{tabularx}
\vspace{-2mm}
\end{table}

\paragraphcompact{Preparation.}
\label{par:preparation}
Published references ground the application taxonomy described in \cref{sec:resource}. They provide context for each field and domain and inform each scenario's scope, node meaning, and edge meaning.
\Cref{tab:grounding-example}  illustrates this grounding at all three levels for the Hyperlink topology example in \cref{tab:example}.
We choose objectives that each make sense in the scenario and can plausibly arise together in one decision. We then record the scenario's node and edge meanings and the selected objectives in the reference graph formulation.

\paragraphcompact{Generation.}
\label{par:generation}
Three distinct models write and revise a problem description that conveys the reference formulation in a suitable genre.
The \emph{Writer} drafts the description for its intended audience.
The \emph{Rephraser} improves the draft's flow and readability while preserving its meaning.
The \emph{Refiner} checks the description against the reference formulation and revises it when needed.
We use GPT-6.1 Terra as the Writer, Claude Haiku 5.5 as the Rephraser, and Gemini 3.8 Flash as the Refiner.
The following excerpts illustrate what each prompt asks the model to do.
\begin{itemize}[labelindent=0pt,leftmargin=*,nosep]
    \item \textbf{Writer.} \textquotedblleft{}Establish the task, requested action and wanted result in an ordinary domain voice.\textquotedblright
    \item \textbf{Rephraser.} \textquotedblleft{}Preserve actors, binding facts, entity/relation meanings, requested result and decision effect. Improve flow, economy and audience fit.\textquotedblright
    \item \textbf{Refiner.} \emph{Assessment prompt.} \textquotedblleft{}Read the exact story as a domain document first. Assess whether its participants would need and plausibly write these particular sentences.\textquotedblright{}
    \emph{Repair prompt.} \textquotedblleft{}Repair this exact story using the validated findings and domain brief. Preserve binding facts, intended entity/relation meanings, independently desired result and decision effect.\textquotedblright{}
\end{itemize}

\paragraphcompact{Verification through editorial review.}
\label{par:editorial-review}
After the Refiner processes the document, the Writer and Rephraser models serve as reviewers to review the document independently.
The reviewer prompt begins, \textquotedblleft{}Independently assess this exact final artifact in a fresh context. No earlier approval is supplied or implied.\textquotedblright{}
As summarized in \cref{tab:quality-controls}, both reviewers check whether the decision is plausible in its application, whether the text supports the intended node and edge meanings and objectives, and whether the description reads naturally in its genre.
They consider plausible alternative interpretations and check that the wording supports the intended nodes, edges, and objectives more clearly than those alternatives.
If a reviewer flags a repairable issue, the pipeline sends the description back to the Refiner and obtains two fresh reviews after revision. The description advances when both reviewers approve it.

\paragraphcompact{Verification through objective recovery.}
\label{par:objective-recovery}
After editorial approval, two models that are not used in generation independently infer the objective set. Each receives the description and shared objective definitions.
The prompt asks it to \textquotedblleft{}Infer how many independently intended structural objectives the document contains.\textquotedblright{}
We use GPT-6 Luna and Gemini 3.6 Flash for this check.
We require both models to recover the exact intended objective set for a description to be included in the dataset. When recovery failures reveal unclear wording, we revise the description and repeat verification. All 324 descriptions in the released dataset satisfy this criterion.

\paragraphcompact{Additional recovery evaluation.}
To assess objective recoverability beyond our quality-control procedure, we additionally evaluated three open-weight models.
They recovered the exact objective set for 69.4\% (Qwen3.5-4B), 75.3\% (Qwen3.5-9B), and 84.0\% (Gemma 4 12B) of the descriptions.
These results suggest that objective recovery remains challenging for some smaller models, highlighting the potential of \resource as training data for improving their ability to extract graph objectives from text.

\paragraphcompact{Human verification.}
We designed the pipeline to automate writing and verification with minimal human intervention. When automated checks left selected cases unresolved, the authors compared the descriptions with their reference formulations and approved targeted wording revisions where needed.
As an additional verification step, three PhD students with expertise in graph mining, graph algorithms, and graph learning confirmed the realism, naturalness, and semantic fidelity of 54 descriptions, one from each scenario.

\paragraphcompact{Extending the dataset.}
The shared formulation schema and generation pipeline let users extend \resource within existing scenarios and to new ones.
Within an existing scenario, users can vary the objectives or genre.
For example, a user could recast the conversation in \cref{tab:example} as an operational email from Maya to Priya while preserving both objectives.
To add a new scenario, users need to define its node and edge meanings and check which objectives fit.
They can then use the same pipeline to generate and verify new description--formulation pairs.

\section{Resource Access and Maintenance}

The \resource browser gives open access to all 324 pairs.\footnote{See \url{https://problem2graph.github.io/}.}
Readers can filter by scenario, genre, and objective count, and hide the formulations to use the descriptions as exercises.
{The browser also links each pair to its application scenario and objective definitions, allowing readers to inspect their supporting references.}
The complete release package contains all description--formulation pairs, the taxonomies, and the prompts and code for generation and verification.\footnote{See \url{https://github.com/Problem2Graph/problem2graph/releases/tag/v1.0.2}.}
The package also includes instructions for extending the dataset to new application scenarios.

The problem descriptions, formulations, and taxonomies are licensed under CC BY 4.0, and the supporting code is licensed under MIT. 
The release package includes a changelog, and users can report corrections through the public issue tracker.\footnote{See \url{https://github.com/Problem2Graph/problem2graph/issues}.}

\section{Ethics, Limitations, and Future Directions}

\paragraphcompact{Ethical use of data and informed consent.}
The problem descriptions depict fictional people and decisions in application scenarios grounded in published references. The three human reviewers voluntarily agreed to participate and to have their feedback reported.

\paragraphcompact{Limitations and future directions.}
The formulations specify the intended graph and objectives at a conceptual level. Adding graph data and constraints would let readers study how these formulations support concrete decisions.
Model-assisted editorial checks may reflect the reviewing models' preferences~\citep{panickssery2024evaluators}.
Future studies could examine how students use the pairs to learn graph formulation and whether training on the pairs improves objective extraction.

\bibliographystyle{ACM-Reference-Format}
\begingroup
\def\href#1#2{\unskip}
\def\showURL#1{\unskip}
\bibliography{references}
\endgroup
\onecolumn
\appendix
\raggedbottom
\section{Application scenario taxonomy}\label{app:scenarios}
\noindent We group applications by the relationships they represent. Domain citations give background. Each row cites the work that motivates its relation. We chose the groupings and modeling rules. Scenario IDs identify the corresponding records in \resource v1.0.2.

\smallskip
\noindent\textbf{Reading the tables.} Each graph is a static snapshot with one node type. It is binary, unweighted and simple. We omit self-loops and merge repeated edges, preserving direction where specified. In a directed row, $i$ is the source and $j$ the destination. A path establishes structural access. Inferring causation, temporal order or feasibility requires further evidence.

\subsection{Infrastructure \& Mobility Systems}\label{field:1}
\noindent We group networks by the physical facilities, routes or services that connect them. The literature covers technological networks~\citep{newman2018p0}, spatial infrastructure and transport~\citep{barthelemy2011spatial} and freight systems~\citep{friesz1986p2}. Economic exchange belongs in Field~\ref{field:6} and software relations in Field~\ref{field:5}.\par
\par\addvspace{6pt}\noindent\textbf{1.1\quad Energy \& Utility Networks}~\citep{chen2021p21}\enspace%
These systems supply or distribute energy and essential utilities. Passenger transport and ecological river passage have separate domains. Connectivity alone cannot establish electrical or hydraulic feasibility.\par\addvspace{3pt}
\begingroup\fontsize{8}{9.3}\selectfont\setlength{\tabcolsep}{4pt}
\noindent\begin{tabularx}{\linewidth}{@{}>{\raggedright\arraybackslash}p{.177\linewidth}>{\raggedright\arraybackslash}p{.105\linewidth}>{\raggedright\arraybackslash}p{.314\linewidth}Y@{}}
\toprule
\textbf{Scenario} & \textbf{Node} & \textbf{Edge} & \textbf{Scope and assumptions}\\
\midrule
\textbf{Transmission topology}\par {\footnotesize\texttt{INF-ENU-01}} & Transmission bus & \textit{Undirected.} A physical transmission line directly connects two transmission buses~\citep{pagani2013p22}. & Power-grid studies use stations or buses as vertices. We retain buses only and merge parallel lines.\\
\addlinespace[4pt]
\textbf{Water distribution}\par {\footnotesize\texttt{INF-ENU-02}} & Water-distribution junction & \textit{Undirected.} A pipe directly connects two water-distribution junctions~\citep{yazdani2011p23}. & Use physical adjacency only. Omit pipe diameter, length and flow.\\
\addlinespace[4pt]
\textbf{Networked microgrid power-sharing capability}\par {\footnotesize\texttt{INF-ENU-04}} & Microgrid & \textit{Undirected.} A direct electrical interconnection permits two microgrids to exchange power under the stated operating rules~\citep{chen2021p21,islam2021p24}. & The sources describe interconnected microgrids and exchange between neighbors. Omit capacity and the amount and direction of actual flow.\\
\bottomrule
\end{tabularx}\par\endgroup
\par\addvspace{6pt}\noindent\textbf{1.2\quad Transportation \& Mobility Networks}~\citep{lin2013p25}\enspace%
Roads and transit connect people and vehicles. A step can represent travel, scheduled service or a transfer. Step counts do not measure time, fare or distance. Freight services are separate.\par\addvspace{3pt}
\begingroup\fontsize{8}{9.3}\selectfont\setlength{\tabcolsep}{4pt}
\noindent\begin{tabularx}{\linewidth}{@{}>{\raggedright\arraybackslash}p{.177\linewidth}>{\raggedright\arraybackslash}p{.105\linewidth}>{\raggedright\arraybackslash}p{.314\linewidth}Y@{}}
\toprule
\textbf{Scenario} & \textbf{Node} & \textbf{Edge} & \textbf{Scope and assumptions}\\
\midrule
\textbf{Road topology}\par {\footnotesize\texttt{INF-TRM-01}} & Road junction & \textit{Directed.} A road segment permits direct travel from road junction $i$ to road junction $j$. A two-way segment produces reciprocal directed edges~\citep{boeing2017p26}. & Follow one-way restrictions in the drivable street graph. Retain road junctions and omit segment length and travel time.\\
\addlinespace[4pt]
\textbf{Transit-stop service}\par {\footnotesize\texttt{INF-TRM-02}} & Transit stop & \textit{Directed.} A scheduled transit trip serves stop $j$ immediately after stop $i$ in its ordered stop sequence~\citep{mobilitydatandp27,shanmukhappa2018p28}. & Use GTFS (General Transit Feed Specification) stop order within the specified schedule and service window. Omit timing, frequency, distance and line identity.\\
\addlinespace[4pt]
\textbf{Transit-line transfer}\par {\footnotesize\texttt{INF-TRM-04}} & Transit line & \textit{Undirected.} Passengers can transfer between two lines at a designated transfer location under the transit system's rules~\citep{sui2019p29,zhao2004p30}. & Fix a system snapshot. Count permitted transfers at a shared station or via an allowed walk. Geometric crossings alone do not qualify. Merge multiple transfer locations.\\
\bottomrule
\end{tabularx}\par\endgroup
\par\addvspace{6pt}\noindent\textbf{1.3\quad Freight \& Logistics Networks}~\citep{hesse2004p31}\enspace%
We model the movement of goods, movement within a warehouse and grouping orders for picking. Passenger service belongs to transportation. Production inputs and international trade belong to Field~\ref{field:6}.\par\addvspace{3pt}
\begingroup\fontsize{8}{9.3}\selectfont\setlength{\tabcolsep}{4pt}
\noindent\begin{tabularx}{\linewidth}{@{}>{\raggedright\arraybackslash}p{.177\linewidth}>{\raggedright\arraybackslash}p{.105\linewidth}>{\raggedright\arraybackslash}p{.314\linewidth}Y@{}}
\toprule
\textbf{Scenario} & \textbf{Node} & \textbf{Edge} & \textbf{Scope and assumptions}\\
\midrule
\textbf{Parcel service network}\par {\footnotesize\texttt{INF-FRL-02}} & Parcel-network facility & \textit{Directed.} At least one scheduled line-haul service directly transports parcels from facility $i$ to facility $j$ without an intervening sorting facility~\citep{lin2004p32,jiang2017p33}. & Use the published line-haul schedule between hubs, depots and other facilities. Omit departure time, frequency, cost, capacity and volume.\\
\addlinespace[4pt]
\textbf{Warehouse traversal topology}\par {\footnotesize\texttt{INF-FRL-03}} & Warehouse travel point & \textit{Directed.} Permitted traversal along one aisle segment leads directly from travel point $i$ to travel point $j$ without an intervening travel point. A two-way segment produces reciprocal directed edges~\citep{roodbergen2001p34,bock2025p35}. & Apply the warehouse traffic rules to the aisle layout. Retain travel direction and omit segment length.\\
\addlinespace[4pt]
\textbf{Order similarity for batching}\par {\footnotesize\texttt{INF-FRL-05}} & Customer order & \textit{Undirected.} Two orders' requested-SKU sets meet a declared overlap-similarity threshold~\citep{chen2005p36}. & The source clusters orders by product association. Fix the order pool, overlap measure and threshold for sets of stock-keeping units (SKUs). Batch membership is a separate outcome.\\
\bottomrule
\end{tabularx}\par\endgroup
\clearpage
\subsection{Biological \& Ecological Systems}\label{field:2}
\noindent We distinguish molecular and cellular organization~\citep{barabasi2004p3}, neural connectivity~\citep{bullmore2009p4} and ecosystems~\citep{proulx2005network}. Environmental passage belongs here, while engineered utility distribution belongs in Field~\ref{field:1}. Graph structure alone cannot establish biological function or the efficacy of an intervention.\par
\par\addvspace{6pt}\noindent\textbf{2.1\quad Molecular \& Cellular Networks}~\citep{barabasi2004p3}\enspace%
We distinguish physical interaction, transcriptional regulation and a projection of metabolic reactions. Pairwise edges capture only part of the biochemistry. Neurons and species have separate domains.\par\addvspace{3pt}
\begingroup\fontsize{8}{9.3}\selectfont\setlength{\tabcolsep}{4pt}
\noindent\begin{tabularx}{\linewidth}{@{}>{\raggedright\arraybackslash}p{.177\linewidth}>{\raggedright\arraybackslash}p{.105\linewidth}>{\raggedright\arraybackslash}p{.314\linewidth}Y@{}}
\toprule
\textbf{Scenario} & \textbf{Node} & \textbf{Edge} & \textbf{Scope and assumptions}\\
\midrule
\textbf{Protein physical interaction}\par {\footnotesize\texttt{BIO-MOL-01}} & Protein & \textit{Undirected.} Two distinct protein species have a documented pairwise physical interaction~\citep{barabasi2004p3}. & Use a declared evidence database and release. Require physical interaction evidence beyond functional association. Merge assays and omit strength and confidence.\\
\addlinespace[4pt]
\textbf{Gene regulatory network}\par {\footnotesize\texttt{BIO-MOL-02}} & Gene & \textit{Directed.} A regulatory product encoded by gene $i$ directly regulates transcription of gene $j$~\citep{karlebach2008p37,schlitt2007p38,salgado2018p39}. & Fix the organism, condition and evidence source. Assign the regulatory product to its encoding gene and merge repeated evidence for each ordered pair.\\
\addlinespace[4pt]
\textbf{Metabolic conversion}\par {\footnotesize\texttt{BIO-MOL-03}} & Metabolite & \textit{Directed.} A declared enabled substrate-to-product pair derived from a curated reaction directly links metabolite $i$ to metabolite $j$~\citep{pearcy2015p40,ravikrishnan2018p96}. & Fix the reaction database and rules for reversible reactions and currency metabolites. We model structural access only. The sources motivate the projection and explain its missing co-reactant constraints.\\
\bottomrule
\end{tabularx}\par\endgroup
{\small\par\addvspace{3pt}\noindent \textit{Metabolic projection.} Specify how to handle reversible reactions and currency metabolites. An edit enables, disables or protects declared pairs in the curated set. A loss removes a specified pair or metabolite. To model a reaction loss instead, track which reactions support each pair and keep the pair while any enabled reaction supports it. A path cannot establish enzyme availability, co-reactant supply, stoichiometric balance, thermodynamic feasibility, flux or synthesis.\par}
\par\addvspace{6pt}\noindent\textbf{2.2\quad Neural Connectivity Networks}~\citep{bullmore2009p4}\enspace%
Anatomical evidence and fitted models give different connections among neurons or regions. Preserve the observation method and direction. Paths alone cannot establish neural function, clinical benefit or a feasible intervention.\par\addvspace{3pt}
\begingroup\fontsize{8}{9.3}\selectfont\setlength{\tabcolsep}{4pt}
\noindent\begin{tabularx}{\linewidth}{@{}>{\raggedright\arraybackslash}p{.177\linewidth}>{\raggedright\arraybackslash}p{.105\linewidth}>{\raggedright\arraybackslash}p{.314\linewidth}Y@{}}
\toprule
\textbf{Scenario} & \textbf{Node} & \textbf{Edge} & \textbf{Scope and assumptions}\\
\midrule
\textbf{Chemical synapse}\par {\footnotesize\texttt{BIO-NEU-01}} & Neuron & \textit{Directed.} One neuron forms a chemical synapse onto another neuron~\citep{varshney2011p41}. & Orient each edge from the presynaptic to the postsynaptic neuron. Combine multiple synapses and omit autapses.\\
\addlinespace[4pt]
\textbf{Tractography-derived structural connectivity}\par {\footnotesize\texttt{BIO-NEU-03}} & Brain region & \textit{Undirected.} A named diffusion-MRI tractography pipeline reconstructs a connection between two regions that satisfies a declared inclusion threshold~\citep{hagmann2008p42}. & Fix one atlas, reconstruction pipeline and threshold. Omit streamline counts. Imaging supports a reconstruction. The anatomy is inferred.\\
\addlinespace[4pt]
\textbf{Model-inferred effective connectivity}\par {\footnotesize\texttt{BIO-NEU-05}} & Brain region & \textit{Directed.} A named effective-connectivity model includes a statistically supported directed influence parameter from one region to another~\citep{friston2003p43}. & Fix the model, dataset and support rule. Keep the direction of supported fitted parameters. Omit magnitudes and repeated estimates.\\
\bottomrule
\end{tabularx}\par\endgroup
\par\addvspace{6pt}\noindent\textbf{2.3\quad Ecological \& Environmental Networks}~\citep{proulx2005network}\enspace%
We model ecological interactions, movement between habitats and downstream passage. Paths represent structural access under stated assumptions. They do not determine flow quantities or ecological effects.\par\addvspace{3pt}
\begingroup\fontsize{8}{9.3}\selectfont\setlength{\tabcolsep}{4pt}
\noindent\begin{tabularx}{\linewidth}{@{}>{\raggedright\arraybackslash}p{.177\linewidth}>{\raggedright\arraybackslash}p{.105\linewidth}>{\raggedright\arraybackslash}p{.314\linewidth}Y@{}}
\toprule
\textbf{Scenario} & \textbf{Node} & \textbf{Edge} & \textbf{Scope and assumptions}\\
\midrule
\textbf{Food web}\par {\footnotesize\texttt{BIO-ECO-01}} & Species & \textit{Directed.} One species consumes another species~\citep{delmas2019p44}. & Specify the evidence set and period. Orient edges from consumer to resource, reversing the energy-flow convention. Omit frequency and cannibalism.\\
\addlinespace[4pt]
\textbf{Species-specific habitat connectivity}\par {\footnotesize\texttt{BIO-ECO-03}} & Habitat patch & \textit{Directed.} A named focal-species dispersal model estimates a direct movement probability from habitat patch $i$ to habitat patch $j$ that meets a declared threshold~\citep{urban2001p45,pavlacky2012p46}. & Fix the species, landscape snapshot, dispersal model and threshold. Dispersal can be asymmetric. Retain the direction and discard the probability after thresholding.\\
\addlinespace[4pt]
\textbf{River flow}\par {\footnotesize\texttt{BIO-ECO-05}} & River reach & \textit{Directed.} Modeled passage from river reach $i$ directly downstream to adjacent reach $j$ at their shared junction is available under the declared conditions~\citep{brakebill2011p47,aho2023p48}. & The geographic network is a fixed directed acyclic graph. For one process, keep only active passages. The sources establish reach adjacency. We specify binary availability, complete closure and protection.\\
\bottomrule
\end{tabularx}\par\endgroup
{\small\par\addvspace{3pt}\noindent \textit{River passage.} A complete closure disables a passage or a reach and its incident edges. Protection prevents a specified loss. The junction remains in place. Count a barrier only if it fully blocks the modeled process. Remediation must change passage to affect the graph. The abstraction omits length, flow, concentrations, behavior, partial permeability, hydraulics and intervention efficacy.\par}
\clearpage
\subsection{Social \& Institutional Systems}\label{field:3}
\noindent We group people and institutions by their social~\citep{borgatti2009network}, organizational~\citep{brass2022p7} or political~\citep{ward2011p8} ties, regardless of industry. Financial transactions belong in Field~\ref{field:6} and news attribution between outlets in Field~\ref{field:4}.\par
\par\addvspace{6pt}\noindent\textbf{3.1\quad Interpersonal \& Online Social Networks}~\citep{borgatti2009network}\enspace%
This domain covers personal ties, measured proximity and account-level resharing. We separate organizational authority and collaboration from personal interaction, and outlet-level republication from account attribution.\par\addvspace{3pt}
\begingroup\fontsize{8}{9.3}\selectfont\setlength{\tabcolsep}{4pt}
\noindent\begin{tabularx}{\linewidth}{@{}>{\raggedright\arraybackslash}p{.177\linewidth}>{\raggedright\arraybackslash}p{.105\linewidth}>{\raggedright\arraybackslash}p{.314\linewidth}Y@{}}
\toprule
\textbf{Scenario} & \textbf{Node} & \textbf{Edge} & \textbf{Scope and assumptions}\\
\midrule
\textbf{Friendship nomination}\par {\footnotesize\texttt{SOC-IOS-01}} & Person & \textit{Directed.} One person nominates another person as a friend under a specified survey~\citep{moody2001p49}. & Fix the survey wave and roster. School friendship nominations illustrate why reciprocity is optional.\\
\addlinespace[4pt]
\textbf{Face-to-face contact}\par {\footnotesize\texttt{SOC-IOS-02}} & Person & \textit{Undirected.} A defined proximity protocol records at least one qualifying encounter between two people within a fixed observation window~\citep{barrat2013p50}. & Specify the sensor and duration criteria. Aggregate encounters over the window and discard order, duration and counts. Contact alone establishes neither friendship nor transmission.\\
\addlinespace[4pt]
\textbf{Content resharing}\par {\footnotesize\texttt{SOC-IOS-05}} & Social-media account & \textit{Directed.} Account $j$ uses the platform's explicit reshare mechanism for content originally created by account $i$~\citep{kwak2010p51,rizoiu2018p97}. & Fix the platform mechanism and window. Direct each edge from original author to reposter. An attribution path can span unrelated items and times. It need not trace forwarding, exposure or diffusion.\\
\bottomrule
\end{tabularx}\par\endgroup
{\small\par\addvspace{3pt}\noindent \textit{Resharing audits.} Specify a budget, candidate accounts and targets. Select accounts retrospectively on the unchanged graph. Compare hop counts only for reachable targets. A path gives no estimate of future campaign reach, speed or causal influence.\par}
\par\addvspace{6pt}\noindent\textbf{3.2\quad Organizational \& Collaboration Networks}~\citep{borgatti2003p52}\enspace%
We distinguish formal authority, informal advice and collaboration within or across organizations. We treat friendship separately. Citations and shared references relate papers in Field~\ref{field:4}.\par\addvspace{3pt}
\begingroup\fontsize{8}{9.3}\selectfont\setlength{\tabcolsep}{4pt}
\noindent\begin{tabularx}{\linewidth}{@{}>{\raggedright\arraybackslash}p{.177\linewidth}>{\raggedright\arraybackslash}p{.105\linewidth}>{\raggedright\arraybackslash}p{.314\linewidth}Y@{}}
\toprule
\textbf{Scenario} & \textbf{Node} & \textbf{Edge} & \textbf{Scope and assumptions}\\
\midrule
\textbf{Formal reporting}\par {\footnotesize\texttt{SOC-ORG-01}} & Employee & \textit{Directed.} One employee formally reports to another employee at a specified organizational snapshot~\citep{hunter2020p53}. & Use direct supervisor identifiers from one personnel snapshot. Allow several supervisors. Omit indirect managers, informal influence and communication.\\
\addlinespace[4pt]
\textbf{Workplace advice}\par {\footnotesize\texttt{SOC-ORG-03}} & Employee & \textit{Directed.} One employee identifies another as a source of professional advice under a specified survey or request record~\citep{cross2001p54}. & Fix the organization, instrument and observation wave. Orient each link from seeker to adviser. Generic messages alone do not qualify.\\
\addlinespace[4pt]
\textbf{Research coauthorship}\par {\footnotesize\texttt{SOC-ORG-04}} & Researcher & \textit{Undirected.} Two distinct researchers coauthor at least one work in a defined corpus and period~\citep{newman2001p55}. & Resolve author identities and fix the corpus and period. Expand each publication to all distinct author pairs. Repeated collaboration adds no weight.\\
\bottomrule
\end{tabularx}\par\endgroup
\par\addvspace{6pt}\noindent\textbf{3.3\quad Political \& International Relations Networks}~\citep{ward2011p8}\enspace%
We model cooperation and coercion among legislators and states. Sanctions represent political action. Trade and credit belong in Field~\ref{field:6}. A formal commitment alone cannot establish actual assistance or a political outcome.\par\addvspace{3pt}
\begingroup\fontsize{8}{9.3}\selectfont\setlength{\tabcolsep}{4pt}
\noindent\begin{tabularx}{\linewidth}{@{}>{\raggedright\arraybackslash}p{.177\linewidth}>{\raggedright\arraybackslash}p{.105\linewidth}>{\raggedright\arraybackslash}p{.314\linewidth}Y@{}}
\toprule
\textbf{Scenario} & \textbf{Node} & \textbf{Edge} & \textbf{Scope and assumptions}\\
\midrule
\textbf{Legislative cosponsorship}\par {\footnotesize\texttt{SOC-POL-01}} & Lawmaker & \textit{Directed.} Lawmaker $i$ cosponsors at least one bill sponsored by lawmaker $j$ within a specified legislative session~\citep{fowler2006p56}. & Fix the legislature, chamber and session. Follow the cosponsor-to-sponsor direction. Two cosponsors need not be adjacent.\\
\addlinespace[4pt]
\textbf{Mutual-defense alliance}\par {\footnotesize\texttt{SOC-POL-03}} & Country & \textit{Undirected.} Two countries are jointly covered by an active formal mutual-defense pact on the reference date~\citep{correlatesofwarproject2013p57,gibler2009alliances}. & Fix the date and treaty type. Project multilateral pacts to country pairs and merge overlaps. Exclude ententes and neutrality or nonaggression agreements. Membership records a commitment.\\
\addlinespace[4pt]
\textbf{Interstate economic sanctions}\par {\footnotesize\texttt{SOC-POL-05}} & Country & \textit{Directed.} Country $i$ imposes or maintains active economic sanctions against country $j$ during a fixed period~\citep{morgan2014p58}. & Fix the Threat and Imposition of Economic Sanctions (TIES) release and window. Exclude threats alone, senders consisting solely of intergovernmental organizations and nonstate-only targets. Omit severity and duration.\\
\bottomrule
\end{tabularx}\par\endgroup
\clearpage
\subsection{Information \& Knowledge Systems}\label{field:4}
\noindent Information networks~\citep{newman2003complex} connect pages, media outlets~\citep{fu2016p10}, publications~\citep{perianes2016bibliometric} and linguistic units~\citep{cong2014p12} through navigation, attribution, citation or language. Execution and security belong in Field~\ref{field:5}. Researcher collaboration belongs in Field~\ref{field:3}.\par
\par\addvspace{6pt}\noindent\textbf{4.1\quad Web \& Media Networks}~\citep{park2003hyperlink}\enspace%
We distinguish available hyperlinks, observed visits and attribution between outlets. Account-level resharing belongs in Field~\ref{field:3}. Aggregate paths need not trace one browsing session or the spread of a single article.\par\addvspace{3pt}
\begingroup\fontsize{8}{9.3}\selectfont\setlength{\tabcolsep}{4pt}
\noindent\begin{tabularx}{\linewidth}{@{}>{\raggedright\arraybackslash}p{.177\linewidth}>{\raggedright\arraybackslash}p{.105\linewidth}>{\raggedright\arraybackslash}p{.314\linewidth}Y@{}}
\toprule
\textbf{Scenario} & \textbf{Node} & \textbf{Edge} & \textbf{Scope and assumptions}\\
\midrule
\textbf{Hyperlink topology}\par {\footnotesize\texttt{IKS-WEB-01}} & Web page & \textit{Directed.} One web page contains a direct hyperlink to another web page at a specified crawl snapshot~\citep{park2003hyperlink}. & Canonicalize page URLs and specify the crawl boundary, snapshot and redirect policy. Preserve source-to-target direction. Repeated links contribute one edge.\\
\addlinespace[4pt]
\textbf{Clickstream navigation}\par {\footnotesize\texttt{IKS-WEB-02}} & Web page & \textit{Directed.} A qualifying user session contains an immediate transition from page $i$ to page $j$ within a fixed observation window~\citep{montgomery2004clickstream}. & Specify session rules, URL normalization, bot filtering and window. Keep immediate transitions. Discard event order beyond adjacency, counts and self-transitions from refreshes.\\
\addlinespace[4pt]
\textbf{News republication}\par {\footnotesize\texttt{IKS-WEB-03}} & News outlet & \textit{Directed.} Outlet $j$ explicitly republishes or reposts an article first published by outlet $i$ under a defined attribution or reprint rule~\citep{fleerackers2026p61}. & Fix the corpus, period and attribution or reprint rule. Aggregate from original outlet to republisher. Similarity, a partnership or a license alone cannot establish a reprint.\\
\bottomrule
\end{tabularx}\par\endgroup
{\small\par\addvspace{3pt}\noindent \textit{Republication audits.} Fix a budget, candidate origins and target outlets. Select origins and attribution paths retrospectively on the unchanged graph. Count hops only to reachable targets. Different articles can supply successive links, so paths cannot establish actual forwarding, timing, exposure, prospective dissemination or causal influence.\par}
\par\addvspace{6pt}\noindent\textbf{4.2\quad Scholarly \& Citation Networks}~\citep{garfield1955p62}\enspace%
These relations link publications. Citation, content similarity and shared references have different construction rules. The authors themselves belong to the collaboration network in Field~\ref{field:3}.\par\addvspace{3pt}
\begingroup\fontsize{8}{9.3}\selectfont\setlength{\tabcolsep}{4pt}
\noindent\begin{tabularx}{\linewidth}{@{}>{\raggedright\arraybackslash}p{.177\linewidth}>{\raggedright\arraybackslash}p{.105\linewidth}>{\raggedright\arraybackslash}p{.314\linewidth}Y@{}}
\toprule
\textbf{Scenario} & \textbf{Node} & \textbf{Edge} & \textbf{Scope and assumptions}\\
\midrule
\textbf{Paper citation}\par {\footnotesize\texttt{IKS-SCH-01}} & Scholarly paper & \textit{Directed.} One scholarly paper cites another paper~\citep{boyack2010p63}. & Fix the corpus and version and resolve paper identities. Orient edges from citing to cited work. Exclude malformed same-paper references and ignore counts.\\
\addlinespace[4pt]
\textbf{Scholarly-paper content similarity}\par {\footnotesize\texttt{IKS-SCH-02}} & Scholarly paper & \textit{Undirected.} Cosine similarity between two papers' title-and-abstract TF-IDF vectors under a specified corpus and preprocessing pipeline meets a declared threshold~\citep{boyack2011p64}. & Combine each title and abstract. Fix corpus, language, text availability, tokenization, case, stop words, stemming and TF–IDF variant. Retain cosine values at or above $\tau$ as unweighted edges.\\
\addlinespace[4pt]
\textbf{Bibliographic coupling}\par {\footnotesize\texttt{IKS-SCH-04}} & Scholarly paper & \textit{Undirected.} Two papers share at least a declared number of references~\citep{kessler1963p65}. & Resolve works in a fixed corpus. Require at least $k$ shared outgoing references. Co-citation instead counts works citing both papers.\\
\bottomrule
\end{tabularx}\par\endgroup
\par\addvspace{6pt}\noindent\textbf{4.3\quad Semantic \& Linguistic Networks}~\citep{cong2014p12}\enspace%
We distinguish grammatical, conceptual and contextual relations. Lemmas, concepts and word types require different identity rules. Co-occurrence alone establishes neither syntax nor synonymy nor entailment. Publication and software relations have separate domains.\par\addvspace{3pt}
\begingroup\fontsize{8}{9.3}\selectfont\setlength{\tabcolsep}{4pt}
\noindent\begin{tabularx}{\linewidth}{@{}>{\raggedright\arraybackslash}p{.177\linewidth}>{\raggedright\arraybackslash}p{.105\linewidth}>{\raggedright\arraybackslash}p{.314\linewidth}Y@{}}
\toprule
\textbf{Scenario} & \textbf{Node} & \textbf{Edge} & \textbf{Scope and assumptions}\\
\midrule
\textbf{Word-type syntactic dependency}\par {\footnotesize\texttt{IKS-LIN-02}} & Lemma & \textit{Directed.} A named parser identifies the first lemma as syntactic governor of the second at least a declared number of times in a fixed corpus~\citep{cech2009p66}. & Fix the parser version, dependency scheme, lemmatizer, corpus and threshold $k$. Aggregate token relations from governor to dependent. Omit labels and counts.\\
\addlinespace[4pt]
\textbf{Immediate lexical hypernymy}\par {\footnotesize\texttt{IKS-LIN-03}} & Lexical concept & \textit{Directed.} Synset $j$ is a directly recorded immediate hypernym of synset $i$~\citep{miller1995p67,princetonuniversityndp98}. & Fix the WordNet edition and part of speech. Follow the direct pointer from a specific synset to a more general one. Omit transitive ancestors. A synset can represent several lemmas.\\
\addlinespace[4pt]
\textbf{Word co-occurrence}\par {\footnotesize\texttt{IKS-LIN-01}} & Normalized word type & \textit{Undirected.} Two distinct normalized word types have at least a declared number of qualifying token-occurrence pairs within a fixed token-position gap in a fixed corpus~\citep{mihalcea2004p68}. & Fix the tokenizer version, normalization, sentence boundaries and filters. For each distinct pair of types, count each same-sentence position pair once up to a maximum gap $w\geq1$, even in overlapping windows. Require $k\geq1$ pairs.\\
\bottomrule
\end{tabularx}\par\endgroup
{\small\par\addvspace{3pt}\noindent \textit{Lexical edits.} For hypernymy, fix the hierarchy constraints and admissible edits. Each added direct assertion must independently satisfy the curation rules, even if a shortcut would shorten a path. For co-occurrence, TextRank motivates windowed adjacency. We fix normalized types and count thresholds. Edits hide, retain or restore eligible links in a fixed-vocabulary view, preserving the evidence. Specify protection and loss tests separately.\par}
\clearpage
\subsection{Computing \& Cyber Systems}\label{field:5}
\noindent We distinguish software execution and dependencies~\citep{myers2003software}, security relations~\citep{wachter2023p14} and integrated circuits~\citep{elsayed2026p15}. The same physical infrastructure may also support a utility network (Field~\ref{field:1}) or a network of published content (Field~\ref{field:4}). Here the relations describe computation.\par
\par\addvspace{6pt}\noindent\textbf{5.1\quad Software \& Distributed-System Networks}~\citep{subelj2012p69}\enspace%
A manifest, an analysis of code and a runtime trace supply different evidence about components. Neither static possibility nor observed events establish every execution or failure sequence. Security capabilities have a separate domain.\par\addvspace{3pt}
\begingroup\fontsize{8}{9.3}\selectfont\setlength{\tabcolsep}{4pt}
\noindent\begin{tabularx}{\linewidth}{@{}>{\raggedright\arraybackslash}p{.177\linewidth}>{\raggedright\arraybackslash}p{.105\linewidth}>{\raggedright\arraybackslash}p{.314\linewidth}Y@{}}
\toprule
\textbf{Scenario} & \textbf{Node} & \textbf{Edge} & \textbf{Scope and assumptions}\\
\midrule
\textbf{Package-release dependency}\par {\footnotesize\texttt{CCS-SDS-01}} & Package release & \textit{Directed.} Release $i$'s manifest declares a direct dependency that resolves to release $j$ under a fixed ecosystem snapshot and named dependency class~\citep{kikas2017p70}. & Fix the ecosystem snapshot, resolver and dependency class. Keep direct declarations only. Multiple declarations may resolve to one release.\\
\addlinespace[4pt]
\textbf{Static function call}\par {\footnotesize\texttt{CCS-SDS-02}} & Software function & \textit{Directed.} A named static-analysis procedure at a specified source revision identifies a direct call site at which function $i$ may invoke function $j$~\citep{murphy1996p71}. & Specify the source revision and static analyzer. Merge call sites, exclude recursive self-calls and keep runtime observations separate.\\
\addlinespace[4pt]
\textbf{Microservice request}\par {\footnotesize\texttt{CCS-SDS-03}} & Logical microservice & \textit{Directed.} Distributed tracing records at least one direct request from service $i$ to service $j$ within a fixed window~\citep{guo2020p72}. & Aggregate runtime instances to logical services within the observation window. Collapse traces by sender and receiver. Discard counts, latency and endpoint details.\\
\bottomrule
\end{tabularx}\par\endgroup
\par\addvspace{6pt}\noindent\textbf{5.2\quad Cybersecurity Networks}~\citep{yan2023p73}\enspace%
This domain distinguishes human-directed actions, state changes and autonomous propagation. A generic dependency, call or request qualifies only if it also satisfies the stated security criterion.\par\addvspace{3pt}
\begingroup\fontsize{8}{9.3}\selectfont\setlength{\tabcolsep}{4pt}
\noindent\begin{tabularx}{\linewidth}{@{}>{\raggedright\arraybackslash}p{.177\linewidth}>{\raggedright\arraybackslash}p{.105\linewidth}>{\raggedright\arraybackslash}p{.314\linewidth}Y@{}}
\toprule
\textbf{Scenario} & \textbf{Node} & \textbf{Edge} & \textbf{Scope and assumptions}\\
\midrule
\textbf{Lateral-movement opportunity}\par {\footnotesize\texttt{CCS-CYB-02}} & Computing host & \textit{Directed.} An attacker controlling host $i$ can obtain execution on host $j$ through one attacker-initiated authentication, credential-use, or interactive-exploitation action under a fixed security snapshot and attacker-capability model~\citep{purvine2016p74}. & Fix the security snapshot and capability model. Count one human-directed action between distinct hosts. Exclude autonomous propagation. Omit costs and vulnerability counts.\\
\addlinespace[4pt]
\textbf{Attack-state transition}\par {\footnotesize\texttt{CCS-CYB-03}} & Modeled security state & \textit{Directed.} One atomic attack action transforms complete security state $i$ into complete security state $j$ under the attack-graph rules~\citep{sheyner2002p75}. & Use one abstraction level. Merge action labels with the same endpoints. A sequence of actions is a path through states.\\
\addlinespace[4pt]
\textbf{Malware transmission opportunity}\par {\footnotesize\texttt{CCS-CYB-05}} & Computing host & \textit{Directed.} Malware of a fixed strain executing on host $i$ can autonomously infect host $j$ through one supported propagation mechanism under a fixed system snapshot without a new attacker action~\citep{chernikova2022p76}. & Fix the strain, snapshot and propagation model. Merge autonomous mechanisms. Omit infection probabilities, observed events and actions requiring a new human decision.\\
\bottomrule
\end{tabularx}\par\endgroup
\par\addvspace{6pt}\noindent\textbf{5.3\quad Hardware \& Circuit Networks}~\citep{huang2021p77}\enspace%
We model data paths, on-chip communication and clock interfaces. Structural paths alone cannot establish signal sensitization, timing closure, correct synchronization or physical feasibility.\par\addvspace{3pt}
\begingroup\fontsize{8}{9.3}\selectfont\setlength{\tabcolsep}{4pt}
\noindent\begin{tabularx}{\linewidth}{@{}>{\raggedright\arraybackslash}p{.177\linewidth}>{\raggedright\arraybackslash}p{.105\linewidth}>{\raggedright\arraybackslash}p{.314\linewidth}Y@{}}
\toprule
\textbf{Scenario} & \textbf{Node} & \textbf{Edge} & \textbf{Scope and assumptions}\\
\midrule
\textbf{Register-to-register combinational reachability}\par {\footnotesize\texttt{CCS-HWC-02}} & Register & \textit{Directed.} A structural path carries data launched from register $i$ to an input of register $j$ through combinational logic without passing through another register~\citep{azriel2023p78,azriel2017p79}. & Project away combinational gates. Omit path counts, delay and same-register feedback. A structural path need not be sensitizable or imply functional influence.\\
\addlinespace[4pt]
\textbf{Network-on-chip topology}\par {\footnotesize\texttt{CCS-HWC-03}} & On-chip router & \textit{Directed.} A physical channel supports direct flit transmission from router $i$ to router $j$~\citep{benini2002p80}. & A bidirectional channel produces reciprocal edges. Several virtual channels on a physical link give one adjacency per direction.\\
\addlinespace[4pt]
\textbf{Clock-domain crossing}\par {\footnotesize\texttt{CCS-HWC-04}} & Clock domain & \textit{Directed.} At least one signal launched by a register in domain $i$ is captured by a register in domain $j$~\citep{schmaltz2007p81}. & Aggregate register-level launch and capture events by ordered domain pair. Ignore synchronizer details, counts and transfers within one domain.\\
\bottomrule
\end{tabularx}\par\endgroup
\clearpage
\subsection{Economic \& Financial Systems}\label{field:6}
\noindent Economic networks~\citep{emmertstreib2018p16} connect firms, countries, financial institutions, occupations or skills. We distinguish production and exchange~\citep{carvalho2019production}, finance~\citep{summer2013p18}, worker mobility~\citep{cheng2020p19} and skills~\citep{alabdulkareem2018p20}. Physical routes belong in Field~\ref{field:1} and social ties in Field~\ref{field:3}. A structural score alone cannot establish an economic outcome or systemic risk.\par
\par\addvspace{6pt}\noindent\textbf{6.1\quad Financial System Networks}~\citep{glasserman2016p82}\enspace%
Exposure, payments and common holdings relate financial institutions in distinct ways. None implies the others or establishes liquidity, contagion or solvency. We treat production exchanges and employee ties separately.\par\addvspace{3pt}
\begingroup\fontsize{8}{9.3}\selectfont\setlength{\tabcolsep}{4pt}
\noindent\begin{tabularx}{\linewidth}{@{}>{\raggedright\arraybackslash}p{.177\linewidth}>{\raggedright\arraybackslash}p{.105\linewidth}>{\raggedright\arraybackslash}p{.314\linewidth}Y@{}}
\toprule
\textbf{Scenario} & \textbf{Node} & \textbf{Edge} & \textbf{Scope and assumptions}\\
\midrule
\textbf{Interbank credit claim}\par {\footnotesize\texttt{EFS-FIN-01}} & Bank & \textit{Directed.} Bank $i$ holds at least one gross direct interbank credit claim on bank $j$ at a specified balance-sheet date before netting~\citep{hledik2023p83,iori2008p84}. & Exposure and lending networks motivate creditor-to-debtor direction. Keep positive gross claims before bilateral or multilateral netting. Omit amounts, indirect claims and internal transfers within one consolidated bank.\\
\addlinespace[4pt]
\textbf{Interbank payment flow}\par {\footnotesize\texttt{EFS-FIN-03}} & Bank & \textit{Directed.} Bank $i$ sends at least one payment directly settled to bank $j$ within a named settlement system and fixed observation window~\citep{soramaki2007p85}. & Fix the settlement system, participants and window. The source studies Fedwire payments. Exclude off-system correspondent transfers and internal transfers. Discard volume and value.\\
\addlinespace[4pt]
\textbf{Portfolio overlap}\par {\footnotesize\texttt{EFS-FIN-04}} & Financial institution & \textit{Undirected.} The cosine similarity between the two institutions' asset-holding value vectors at the same reporting date meets a declared threshold~\citep{shao2024p86}. & Fix asset identities, valuation basis, reporting date and threshold. Use cosine similarity of portfolio values only to decide adjacency.\\
\bottomrule
\end{tabularx}\par\endgroup
\par\addvspace{6pt}\noindent\textbf{6.2\quad Trade \& Production Networks}~\citep{serrano2003p87}\enspace%
We model merchandise exchange, production inputs and resource reuse. The physical routes belong in Field~\ref{field:1}. Paths alone cannot establish material compatibility, quantity balance or realized resilience.\par\addvspace{3pt}
\begingroup\fontsize{8}{9.3}\selectfont\setlength{\tabcolsep}{4pt}
\noindent\begin{tabularx}{\linewidth}{@{}>{\raggedright\arraybackslash}p{.177\linewidth}>{\raggedright\arraybackslash}p{.105\linewidth}>{\raggedright\arraybackslash}p{.314\linewidth}Y@{}}
\toprule
\textbf{Scenario} & \textbf{Node} & \textbf{Edge} & \textbf{Scope and assumptions}\\
\midrule
\textbf{International merchandise trade}\par {\footnotesize\texttt{EFS-TRP-01}} & Country & \textit{Directed.} Country $i$'s merchandise exports to country $j$ meet a declared inclusion threshold in a specified year~\citep{fagiolo2009p88}. & Fix the data source, year, product coverage and threshold. Use exporter-to-importer direction. Aggregate product lines. Exclude domestic trade and services.\\
\addlinespace[4pt]
\textbf{Firm supply chain}\par {\footnotesize\texttt{EFS-TRP-03}} & Firm & \textit{Directed.} Firm $i$ directly supplies a production input to firm $j$ during a specified active-relationship period~\citep{bernard2019p89}. & Fix the period of active supply. Consolidate firms and exclude internal transfers and inferred indirect tiers. Discard product variety, transaction counts and values.\\
\addlinespace[4pt]
\textbf{Industrial symbiosis}\par {\footnotesize\texttt{EFS-TRP-05}} & Industrial facility & \textit{Directed.} Facility $i$ sends a residual material, byproduct, waste stream, or recoverable energy stream that facility $j$ uses as an input~\citep{ashton2008p90}. & Use the supplying and receiving facilities as endpoints. Combine qualifying resource streams. Omit quantities, ordinary utilities, services and primary raw-material purchases.\\
\bottomrule
\end{tabularx}\par\endgroup
\par\addvspace{6pt}\noindent\textbf{6.3\quad Labor \& Skill Networks}~\citep{guerrero2013p91}\enspace%
Employment gives meaning to transitions and skill associations. Personal ties belong in Field~\ref{field:3} and lexical meaning in Field~\ref{field:4}. Similarity paths need not record actual moves or guarantee retraining routes.\par\addvspace{3pt}
\begingroup\fontsize{8}{9.3}\selectfont\setlength{\tabcolsep}{4pt}
\noindent\begin{tabularx}{\linewidth}{@{}>{\raggedright\arraybackslash}p{.177\linewidth}>{\raggedright\arraybackslash}p{.105\linewidth}>{\raggedright\arraybackslash}p{.314\linewidth}Y@{}}
\toprule
\textbf{Scenario} & \textbf{Node} & \textbf{Edge} & \textbf{Scope and assumptions}\\
\midrule
\textbf{Occupational mobility}\par {\footnotesize\texttt{EFS-LAB-02}} & Occupation & \textit{Directed.} At least a declared number of workers in occupation $i$ next appear in occupation $j$ within a fixed period and maximum transition gap~\citep{delriochanona2021p92}. & Fix occupation codes, period, maximum gap and worker threshold. Deduplicate workers and exclude stays. Keep the direction of the next move and omit counts and probabilities.\\
\addlinespace[4pt]
\textbf{Skill co-demand}\par {\footnotesize\texttt{EFS-LAB-03}} & Skill & \textit{Undirected.} Two normalized skills co-occur in at least a declared number of deduplicated job advertisements from a specified labor market and time window~\citep{liu2025p93}. & Fix the labor market, time window, normalization and threshold. Count a skill pair once per distinct advertisement. Retain only whether the count reaches the threshold.\\
\addlinespace[4pt]
\textbf{Occupation skill similarity}\par {\footnotesize\texttt{EFS-LAB-04}} & Occupation & \textit{Undirected.} The cosine similarity between two occupations' skill-requirement vectors in a specified data release meets a declared threshold~\citep{frank2024p94,oecd2022p95}. & Frank et al. relate skill similarity to mobility. The OECD describes the cosine comparison. Fix the release, skill taxonomy, vector weights and threshold. Discard similarity magnitude after comparison.\\
\bottomrule
\end{tabularx}\par\endgroup

\clearpage
\section{Graph objective taxonomy}\label{app:objectives}\fontsize{8.5}{10}\selectfont
\noindent Each objective combines a \emph{family}, a \emph{direction} and a \emph{decision type} ($6\times2\times2=24$ triples). A formulation contains an unordered set of one to three objectives from distinct families. Count only intended outcomes. Constraints, background facts and incidental effects do not add objectives.

\par\addvspace{6pt}\noindent\textbf{Direction.} To \emph{promote} a property is to increase, establish, maximize or preserve it. To \emph{reduce} it is to decrease, eliminate, minimize or suppress it. For example, promoting path distance means seeking a longer shortest route.

\par\addvspace{6pt}\noindent\textbf{Decision type.} \emph{Selection} returns an existing object, grouping or case without changing the graph under evaluation. \emph{Intervention} changes the usable graph or its availability under disruption, including in a planning simulation. For example, choosing a route is selection. Closing a link is intervention.

\par\addvspace{6pt}\noindent Each example quotes the dataset record identified on the right. The triple describes the objective of the full request.

\subsection{Reachability}\label{obj:reachability}
\noindent A required pair is reachable if at least one path connects its endpoints~\citep{warshall1962p99}. Respect the order in directed graphs. For several pairs, count those with a path. \emph{Promote} establishes or preserves access. \emph{Reduce} blocks access or isolates targets. A disruption condition points to robustness, while a preference over hop counts points to path distance.\par
\par\addvspace{3pt}\noindent\textbf{Reachability $\cdot$ Reduce $\cdot$ Intervention}\hfill Hyperlink topology\quad{\small\texttt{IKS-WEB-01-N1-R1}}\par
{\small\noindent``For each eligible set of link changes, count how many other pages offer a route to the agreed targets, either directly or through intermediate pages. Recommend the option with the lowest count. Once you've settled on the combination, apply it in the comparison view for the planning replay.''\par}
\subsection{Robustness}\label{obj:robustness}
\noindent Albert et al.~\citep{albert2000p100} study the effects of node loss. We ask whether required connections survive a specified node or edge loss. Disjoint paths can preserve access. \emph{Promote} favors survival. \emph{Reduce} favors cases that are easier to disconnect, as in \cref{tab:example}. The test concerns connectivity after failure. Ordinary access, prominence under normal conditions and route length answer different questions.\par
\par\addvspace{3pt}\noindent\textbf{Robustness $\cdot$ Promote $\cdot$ Intervention}\hfill Networked microgrid power-sharing capability\quad{\small\texttt{INF-ENU-04-N1-R1}}\par
{\small\noindent``For each eligible combination of availability changes, replay the loss of one interconnection at a time. The team prefers the combination that keeps the two designated microgrids connected for power sharing in the most loss scenarios.''\par}
\subsection{Centrality}\label{obj:centrality}
\noindent Freeman~\citep{freeman1978p101} distinguishes degree, closeness and betweenness for nodes. We consider the role of a focal node or edge as a hub, broker, gateway or intermediary. \emph{Promote} increases prominence. \emph{Reduce} lessens reliance on the focal element. A neighbor count alone need not imply prominence. Graph-wide concentration is centralization. Failure impact alone concerns robustness.\par
\par\addvspace{3pt}\noindent\textbf{Centrality $\cdot$ Promote $\cdot$ Intervention}\hfill Skill co-demand\quad{\small\texttt{EFS-LAB-03-N1-R1}}\par
{\small\noindent``Starting from the baseline comparison view, I want an eligible combination of changes that makes data analysis a stronger intermediary. More of the shortest co-demand chains between other skills should run through it.''\par}
\subsection{Density}\label{obj:density}
\noindent Charikar~\citep{charikar2000p102} studies dense undirected subgraphs using average degree. We measure the share of eligible pairs with a direct edge, keeping eligibility and edge rules fixed. \emph{Promote} favors a higher share. \emph{Reduce} favors sparsity. Raw graph size, triangle closure and concentration within groups measure different properties.\par
\par\addvspace{3pt}\noindent\textbf{Density $\cdot$ Promote $\cdot$ Selection}\hfill Transit-stop service\quad{\small\texttt{INF-TRM-02-N1-R1}}\par
{\small\noindent``For each case, check what share of the eligible stop pairs are directly connected, meaning one stop is served immediately after the other on a scheduled trip. I'd prefer the case with the higher share.''\par}
\subsection{Community separation}\label{obj:community_separation}
\noindent For a specified or selected partition, compare connectivity within groups with connectivity across groups~\citep{newman2004p103}. \emph{Promote} strengthens the contrast in favor of internal links. \emph{Reduce} weakens it relative to other options, even if most links still stay within groups. Internal abundance alone concerns density. Matching by a scalar or ordinal attribute is assortative mixing.\par
\par\addvspace{3pt}\noindent\textbf{Community separation $\cdot$ Promote $\cdot$ Selection}\hfill Friendship nomination\quad{\small\texttt{SOC-IOS-01-N1-R2}}\par
{\small\noindent``We want the case where respondents' friend nominations are most concentrated within those established groups, compared with nominations that cross between groups.''\par}
\subsection{Path distance}\label{obj:path_distance}
\noindent Dijkstra~\citep{dijkstra1959p104} studies shortest paths with positive edge lengths. We give each edge unit length and count hops on shortest paths between fixed, reachable endpoints. \emph{Promote} lengthens that shortest path. \emph{Reduce} shortens it. Disconnection earns no credit for extra distance. Path existence concerns reachability, and continued access after a loss concerns robustness. Edge costs, elapsed time and physical length lie outside this definition.\par
\par\addvspace{3pt}\noindent\textbf{Path distance $\cdot$ Reduce $\cdot$ Selection}\hfill Food web\quad{\small\texttt{BIO-ECO-01-N1-R1}}\par
{\small\noindent``For each case, check the shortest recorded feeding chain from our agreed starting species to the target, following each relationship from consumer to resource. I'd prefer the case with the shorter shortest chain between those species.''\par}

\end{document}